\documentclass[10pt]{article}

\usepackage[margin=0.76in,columnsep=0.23in]{geometry}
\usepackage{lmodern}
\usepackage{microtype}
\usepackage{amsmath,amssymb}
\usepackage{booktabs,graphicx,caption}
\usepackage[numbers,sort&compress]{natbib}
\usepackage{xurl}
\usepackage[hidelinks]{hyperref}

\hypersetup{
  pdftitle={When Good Plans Rank Low: A Geometry-Guided Planner for Visual World Models},
  pdfauthor={Dongquan Zheng, Haowen Shi, Tengfei Shao}
}
\newcommand{\authorblock}[4]{%
  \begin{minipage}[t]{0.32\textwidth}\centering
    {\large\bfseries #1\par}
    \vspace{0.25em}
    \vbox to 3.1\baselineskip{\small\centering #2\par #3\par\vfil}
    {\footnotesize\texttt{#4}\par}
  \end{minipage}%
}
\begin{document}
\twocolumn[{%
  \begingroup
  \renewcommand{\title}[1]{%
    \begin{center}
      {\LARGE\bfseries #1\par}
      \vspace{0.45em}
      \authorblock{Dongquan Zheng}
        {Tilburg School of Humanities and Digital Sciences}
        {Tilburg University}{d.zheng@tilburguniversity.edu}\hfill
      \authorblock{Haowen Shi}
        {School of Management and Engineering}
        {Capital University of Economics and Business}{12026211009@cueb.edu.cn}\hfill
      \authorblock{Tengfei Shao}
        {Global Education Center}
        {Waseda University}{tengfei.shao@toki.waseda.jp}
    \end{center}
    \vspace{0.4em}%
  }
  \title{When Good Plans Rank Low: A Geometry-Guided Planner for Visual World Models}

\begin{abstract}
A visual world-model planner can rank a route that fails to clear an obstacle above one that clears it, even when both outcomes can be read from its predicted endpoints. We identify such cases in TwoRoom, PointMaze, and Wall by replaying the same candidate action sequences in simulation and checking whether a linear position readout distinguishes their outcomes. We introduce a geometry-guided planner that scores direct motion in a position-sensitive subspace of the frozen model's predictions and uses visible openings to guide detours. The controller executes short action segments and replans from new observations. Across 1,152 paired trials in nine task--model combinations, the planner raises the goal-reaching rate from 61.1\% to 100.0\% and takes 10.7 fewer environment steps on average across the 704 trials that both planners solve.
\end{abstract}

  \begin{center}
    \includegraphics[width=\textwidth]{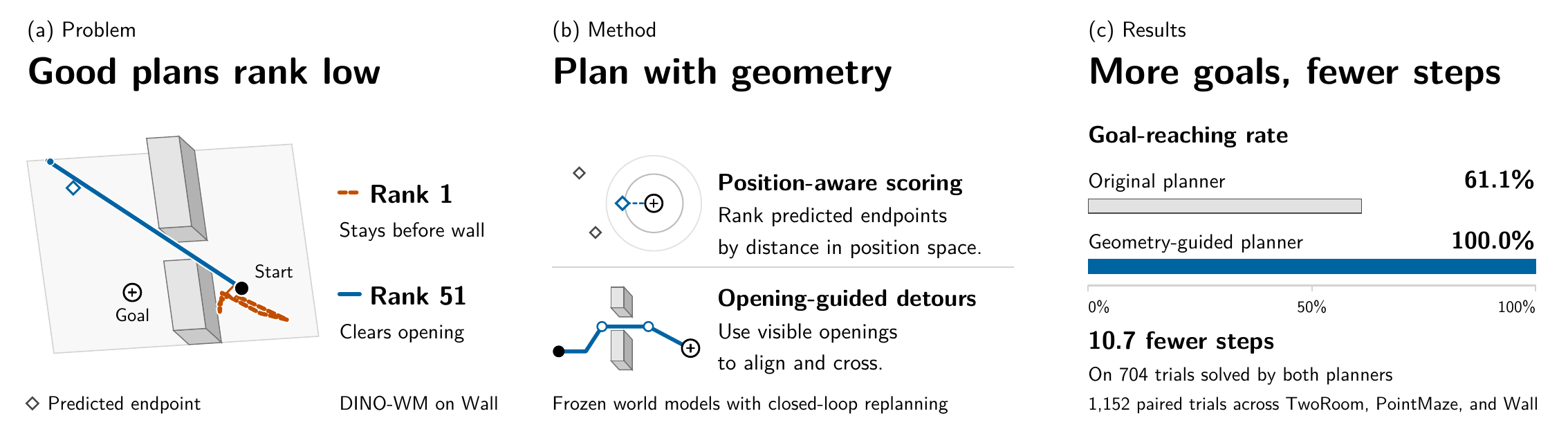}
    \captionsetup{hypcap=false}
    \captionof{figure}{\textbf{From plan ranking to closed-loop outcomes.} (a) Two of 60 candidate sequences evaluated by DINO-WM on Wall. Lines show simulator replays. The rank-1 sequence remains on the starting side of the wall, and the rank-51 sequence clears the opening. Diamonds show positions decoded from the model's predicted endpoints. (b) The planner scores direct motion by projected goal distance and uses observed openings for detours. (c) Goal-reaching results across nine task--model combinations. The step difference is evaluated on common successes.}
    \label{fig:overview}
  \end{center}
  \endgroup
  \vspace{0.6em}
}]

\section{Introduction}
\label{sec:intro}

On Wall, DINO-WM's planner assigns first place to a route that stays on the starting side of the wall and ranks a route that clears the opening 51st out of 60 (Figure~\ref{fig:overview}a). A linear readout places both predicted endpoints on their correct sides of the wall. The two routes therefore expose a specific error: the native goal cost ranks them in the wrong order for clearing the opening, even though its inputs preserve the crossing distinction.

Visual world models support goal-conditioned planning by predicting the outcomes of candidate actions~\citep{bar2025navigation,zhou2025dino,sobal2025pldm,maes2026lewm,terver2026jepa,yin2026ddp}. A common planner ranks predicted endpoints by their distance to a goal embedding, executes an action prefix, and replans. To test whether the Wall failure recurs, we replay fixed candidate sets from the same start. We look for a pair in which the top-ranked route fails to clear the obstacle and a lower-ranked route clears it. For each such pair, we check whether a readout of the original predicted endpoints agrees with both replay outcomes.

We design the planner around two local decisions. Where a direct approach is appropriate, we use a position-sensitive score to compare model predictions. Where the route requires a detour, moving closer to the final goal can leave the agent on the wrong side of an obstacle. The detour controller aims for a visible opening and uses estimated motion to align and cross it. Both branches operate in a receding-horizon loop, and the world models remain frozen.

\begin{samepage}
Our contributions are as follows.
\begin{itemize}
  \item We measure how often a fixed bank contains a crossing that the native cost ranks below a blocked route, even when both outcomes agree with the position readout on the predicted endpoints.
  \item We build a closed-loop planner with projected goal scoring for direct motion and a geometry controller for bottleneck traversal.
  \item In nine task--model combinations, the full planner raises success from 704 to 1,152 out of 1,152 paired trials. Among the 704 common successes, it takes 10.7 fewer environment steps on average.
\end{itemize}
\end{samepage}

\section{Related Work}

\paragraph{Evaluating the planning score.}
\citet{zhang2026select} replay candidates from several proposal sources and measure regret under costs on predicted and observed endpoints. We audit a local event, obstacle clearance, and use the readout of the scored predictions to identify pairs where the native cost reverses the order of the crossing and blocked routes.

\paragraph{Goal costs and intermediate targets.}
DA-LeWM uses action-conditioned auxiliary objectives during world-model training to improve rank agreement with simulator costs~\citep{wang2026decision}. TEMPO learns a latent distance from elapsed steps along trajectories~\citep{moukheiber2026tempo}. \citet{mylonas2026costs} fit a goal-cost adapter by collecting trajectories from progressively farther starts in DotWall and PointMaze. Graph Anchors uses recorded transitions to build a graph and select short-range targets along a graph route~\citep{sakib2026anchors}. Our direct-motion cost uses position calibration, and our detour controller takes its targets from openings visible in the current scene.

\paragraph{Action search.}
iCEM adds temporally correlated proposals and candidate reuse to CEM, while MPPI updates the proposal with cost-weighted samples~\citep{pinneri2021icem,williams2017mppi}. GRASP relaxes learned dynamics constraints, and Sparse Imagination cuts the number of tokens used during prediction~\citep{psenka2026grasp,chun2026sparse}. We compare against rate-matched CEM and budget-adapted iCEM with native scoring, and test the planner with iCEM and MPPI as alternative searchers.

\section{Diagnosing Plan Misranking}
\label{sec:diagnostic}

Let $o$ be a start observation, $g$ a goal observation, and $\mathcal{A}=\{a_i\}_{i=1}^{N}$ a fixed bank of action sequences. The frozen model predicts the terminal representation $\hat z_i$ for each sequence, and $c_i$ is its original goal cost. We replay the same sequence from the same state and set $b_i=1$ if the simulated endpoint clears a predetermined obstacle boundary. A linear position readout on $\hat z_i$ gives $\hat b_i$ using the same boundary. The readout is fitted on position-labeled observations outside the evaluation episodes. We compute both $c_i$ and $\hat b_i$ from one prediction per candidate.

Write $\mathcal{C}=\{i:b_i=1\}$ and $i^\star=\arg\min_i c_i$ with the original tie rule. Coverage means $\mathcal C\ne\emptyset$. A strict misranking requires coverage, $b_{i^\star}=0$, and $c_{i^\star}+\epsilon<\min_{j\in\mathcal C}c_j$, where $\epsilon=10^{-6}$ in the compact audit. We count a \emph{prediction-readable misranking} when, in addition,
\begin{equation}
  \hat b_{i^\star}=0,\qquad
  \exists\,j\in\mathcal C\text{ with }\hat b_j=1.
  \label{eq:witness}
\end{equation}
Each witness holds the start, candidate bank, and model predictions fixed. The readout agrees with simulator replay on opposite clearance labels for the two candidates, so the pair establishes an error in the ordering used for this local progress event. Prediction errors in other candidates or at intermediate times can still affect planning.

Of the 132 model--start pairs in the compact detour audit, 108 contain a crossing candidate and 21 meet the full witness condition (Table~\ref{tab:diagnostic}). PointMaze accounts for 17 of the 21 witnesses. TwoRoom has coverage on four of twelve detours per model, which limits the number of cases in which an ordering error can be diagnosed. On an independent Wall detour panel, 63 of 72 pairs have coverage, 17 have strict misranks, and 10 have prediction-readable misranks, including three for JEPA-WM. The paired routes in Figure~\ref{fig:overview}a come from a standalone Wall audit.

\begin{table*}[t]
  \centering
  \caption{Fixed-candidate audit on detour starts. Coverage counts banks with an actually crossing candidate. Strict and readable counts use the same banks. Each entry counts model--start pairs.}
  \label{tab:diagnostic}
  \begin{tabular}{llrrrr}
    \toprule
    Environment & Model & Starts & Coverage & Strict misranks & Prediction-readable \\
    \midrule
    TwoRoom   & LeWM        & 12 & 4  & 4 & 1 \\
              & Delta-JEPA  & 12 & 4  & 4 & 1 \\
              & DINO-WM     & 12 & 4  & 4 & 0 \\
    PointMaze & DINO-WM     & 16 & 16 & 7 & 6 \\
              & JEPA-WM     & 16 & 16 & 9 & 8 \\
              & DDP-WM      & 16 & 16 & 7 & 3 \\
    Wall      & DINO-WM     & 16 & 16 & 3 & 1 \\
              & JEPA-WM     & 16 & 16 & 0 & 0 \\
              & DDP-WM      & 16 & 16 & 1 & 1 \\
    \bottomrule
  \end{tabular}
\end{table*}

\section{Geometry-Guided Planner}
\label{sec:planner}

\paragraph{Position-sensitive scoring.}
Let $E(g)=z_g$ be the encoded goal and $\hat z_h(a)$ the latent predicted at horizon $h$ under action sequence $a$. We use an orthonormal basis $U$ for the position-sensitive directions of the frozen visual embeddings and score a candidate by
\begin{equation}
  C_{\mathrm{pos}}(a;g,h)
  =\left\|U^\top\big(\hat z_h(a)-z_g\big)\right\|_2^2.
  \label{eq:position_cost}
\end{equation}
For PointMaze and Wall, we regress the two position coordinates on flattened visual features using ridge regression over 256 calibration images. The thin QR factorization of the regression weights gives $U$. We measure readout error on 96 held-out images. TwoRoom uses checkpoint-specific bases fitted before evaluation. The predictor rolls forward the original embeddings. The planner applies the projection in Equation~\eqref{eq:position_cost} when it scores endpoints.

\paragraph{Direct-motion search.}
Each cross-entropy method (CEM) iteration samples action sequences, ranks the predicted endpoints, and refits the proposal to the lowest-cost candidates. The mean proposal supplies up to five actions before replanning. The direct branch scores five-step predictions in PointMaze and Wall. PointMaze chooses between the search proposal and a geometric action block by ranking predicted clearance violations, arrival time, and terminal position and velocity error. Wall checks the proposed block against the observed obstacle and can substitute a geometric block when the proposal is unsafe. The TwoRoom implementation uses checkpoint-specific search rules. For LeWM, the planning horizon is ten steps. During the first five iterations of the initial search, the five-step score updates the first five actions and the ten-step score updates the rest of the plan.

\paragraph{Opening-guided detours.}
The detour branch estimates the obstacle boundaries and opening from the current image. It uses the estimated agent position and, where needed, velocity to align on the approach side, traverse the opening, and then approach the goal. TwoRoom chooses a crossing height inside the visible opening by minimizing the number of actions in an approach, crossing, and finish route. Wall uses image-derived targets for these stages. PointMaze combines a local dynamics approximation with a finite set of entry and exit times. Given a pair of times, predicted positions and velocities are affine in the chosen action variables. The solver maximizes clearance subject to bounds on actions, velocity, and corridor position, with finish-stage checks for stopping room beyond the proposed block.

In the main benchmark, PointMaze and Wall select the route from the observation and goal images by testing whether the start--goal segment intersects the obstacle after accounting for clearance. Their detour controller produces action blocks directly from geometry and can bypass model rollouts. The earlier compact-budget configuration uses predefined route labels for these two environments.

\section{Closed-Loop Evaluation}
\label{sec:results}

\paragraph{Protocol.}
The main panel has 192 start--goal conditions in TwoRoom and 96 each in PointMaze and Wall. Each condition is run with all three backbones for its environment, yielding 1,152 model--start pairs. The original and geometry-guided planners share checkpoints, starts, goals, episode caps, and search seeds. Their nominal CEM sample and iteration budgets are $300\times30$ for LeWM and Delta-JEPA on TwoRoom, $40\times6$ for DINO-WM on TwoRoom, and $60\times6$ on PointMaze and Wall. Shorter horizons and geometric action blocks can reduce actual model evaluations. The cap is 60 steps on TwoRoom and 75 on PointMaze and Wall.

\paragraph{Metrics.}
Success is first arrival inside the task's goal radius within the cap. A collision case has at least one obstacle contact. We report the capped mean step count, which assigns the cap to failures, and the mean paired step savings among common successes. For pooled differences we resample start--goal conditions within each environment and keep all three backbone comparisons together for each sampled condition. The percentile intervals use 20,000 such resamples.

\begin{table*}[t]
  \centering
  \caption{Paired goal reaching. Original and geometry-guided planners start from the same conditions. Step savings average the per-pair reduction among cases solved by both planners. The pooled mean weights cases equally.}
  \label{tab:main}
  \begin{tabular}{llrrrrrr}
    \toprule
    Environment & Model & Pairs & Original & Geometry-guided & Both & Steps saved & Collision cases \\
    \midrule
    TwoRoom   & LeWM        & 192 & 50 & 192 & 50 & 11.92 & $103\to14$ \\
              & Delta-JEPA  & 192 & 88 & 192 & 88 & 2.26  & $87\to12$ \\
              & DINO-WM     & 192 & 75 & 192 & 75 & 3.17  & $79\to9$ \\
    PointMaze & DINO-WM     & 96  & 56 & 96  & 56 & 9.64  & $83\to0$ \\
              & JEPA-WM     & 96  & 87 & 96  & 87 & 16.01 & $85\to0$ \\
              & DDP-WM      & 96  & 77 & 96  & 77 & 15.88 & $86\to0$ \\
    Wall      & DINO-WM     & 96  & 91 & 96  & 91 & 9.68  & $74\to0$ \\
              & JEPA-WM     & 96  & 92 & 96  & 92 & 14.12 & $64\to0$ \\
              & DDP-WM      & 96  & 88 & 96  & 88 & 12.99 & $57\to0$ \\
    \midrule
    \multicolumn{2}{l}{Pooled} & 1,152 & 704 & 1,152 & 704 & 10.67 & $718\to35$ \\
    \bottomrule
  \end{tabular}
\end{table*}

\begin{figure*}[t]
  \centering
  \includegraphics[width=\textwidth]{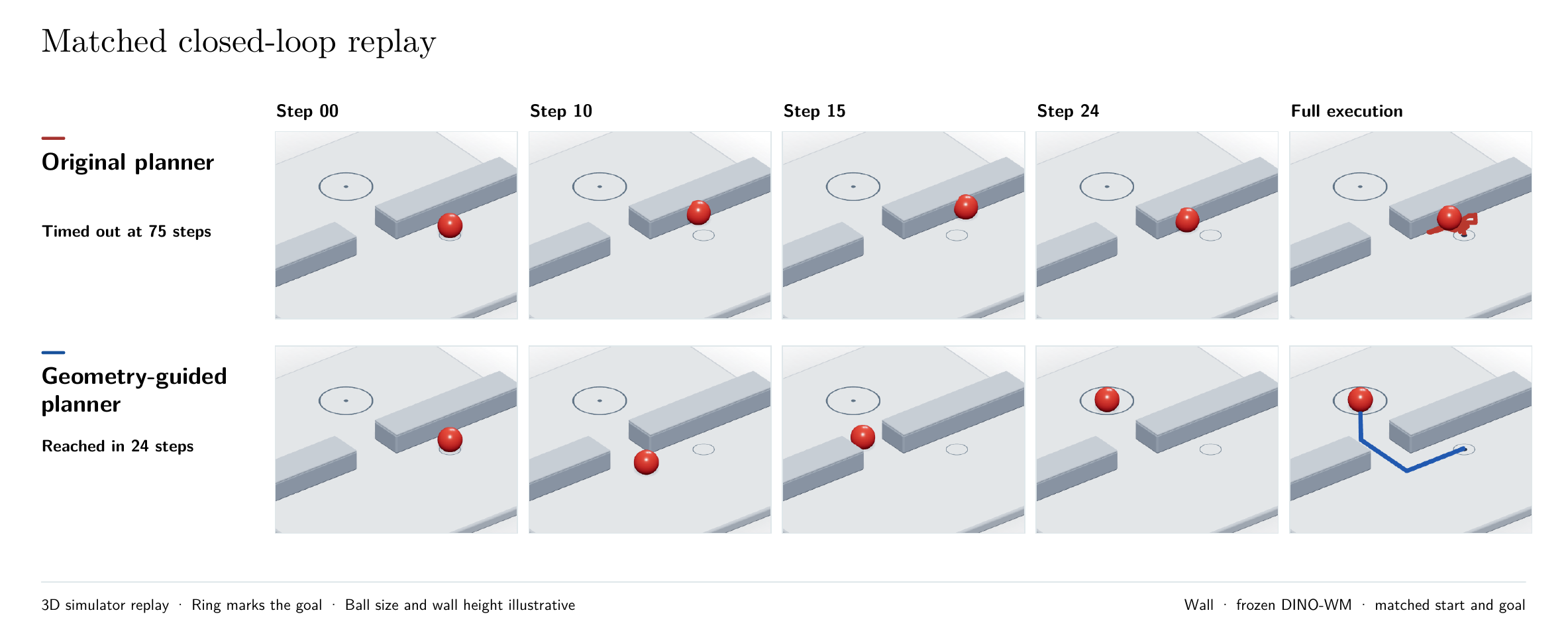}
  \caption{Matched DINO-WM example in Wall under the earlier compact-budget protocol. Both planners start at the same state and use the same goal. The original controller times out at 75 actions. The earlier geometry-guided controller reaches the goal in 24. The ball size and wall height are illustrative.}
  \label{fig:trajectory}
\end{figure*}

\paragraph{Goal reaching.}
The full planner reaches 1,152 goals compared with 704 for the original planners, a gain of 38.9 percentage points (95\% interval $[35.7,42.1]$). Success improves in all nine configurations (Table~\ref{tab:main}). On common successes it saves 10.7 steps (95\% interval $[9.8,11.6]$), and mean capped steps fall from 39.55 to 17.84. The earlier planner reaches 1,148 goals with 20.15 capped steps on the same benchmark. In the separate compact-budget evaluation, the earlier planner and its original-planner comparison reach 1,148 and 658 goals, respectively. Figure~\ref{fig:trajectory} illustrates one episode from that compact-budget evaluation.

\paragraph{Component ablations.}
On TwoRoom detours, optimizing the opening height reduces mean steps from 32.06 to 28.32 for each backbone. On PointMaze direct routes, motion selection removes all 62 collision cases across the three backbones and restores one DDP-WM arrival. Finish optimization saves 0.09 steps on PointMaze detours, with success unchanged. On Wall direct routes, the runtime guard removes five collision cases, with success unchanged. The compact-budget ablations additionally show benefits from opening-guided control on Wall and joint crossing in PointMaze, while the position-score ablation improves DDP-WM PointMaze by one success.

\paragraph{Search and cost comparisons.}
Table~\ref{tab:search_comparison} compares search methods on the same 576 PointMaze and Wall trials. Rate-matched CEM, budget-adapted iCEM, and MPPI use native scoring as standalone baselines. Adding our planner increases arrivals with both iCEM and MPPI. On the 192 direct routes, capped mean steps fall from 37.83 to 8.88 with iCEM and from 18.72 to 9.04 with MPPI. The planner executes search proposals in 294 of 412 iCEM calls and 308 of 414 MPPI calls. Its detour branch bypasses both searchers.

\begin{table}[!ht]
  \centering
  \caption{Search baselines and planner transfer on the same 576 PointMaze and Wall trials. Steps are averaged with timeouts counted at the cap. Wall cases count trials with at least one wall contact.}
  \label{tab:search_comparison}
  \small
  \setlength{\tabcolsep}{4pt}
  \begin{tabular}{lrrr}
    \toprule
    Method & Arrivals & Steps & Wall cases \\
    \midrule
    Native planner           & 491 & 35.88 & 449 \\
    Rate-matched CEM         & 551 & 30.88 & 519 \\
    Budget-adapted iCEM      & 473 & 40.91 & 525 \\
    MPPI                     & 513 & 31.70 & 421 \\
    \midrule
    Proposed (default)       & 576 & 16.83 & 0 \\
    iCEM + proposed          & 576 & 16.74 & 0 \\
    MPPI + proposed          & 576 & 16.79 & 0 \\
    \bottomrule
  \end{tabular}
\end{table}

Our TEMPO adaptations~\citep{moukheiber2026tempo} reach 54/192 for LeWM on TwoRoom and 82/96 for DINO-WM on Wall. The full planner reaches 192/192 and 96/96 on the corresponding starts.

\paragraph{Held-out layouts.}
Across three held-out layouts per environment (432 model--start pairs), the full planner reaches 432 goals compared with 424 for the earlier planner. Mean capped steps fall from 20.69 to 16.03, and wall contact cases fall from 91 to 8. In a separate two-layout PointMaze control, image-based and predefined-label dispatch each reach 94/96, and a geometry-only controller reaches 96/96. This identifies a setting where replacing world-model search on direct motion can suffice.

\section{Limitations and Conclusion}

The audit measures whether a particular crossing was present, visible to a position readout, and misranked. Its counts depend on candidate coverage and the crossing boundary. The planner uses labeled calibration images and geometry extractable from the evaluated simulator scenes. The held-out layouts vary obstacle geometry within the same environments. The pooled intervals quantify variation across starts for the tested environments and checkpoints. Shared detour trajectories remain shared across backbones.

In the evaluated settings, frozen representations preserve distinctions that the native goal cost can misrank. The geometry-guided planner improves closed-loop arrival across the tested navigation configurations. The optimizer comparisons and geometry-only control help identify where the planner uses world-model search and where local geometry is sufficient.

\paragraph{Generative AI disclosure.}
OpenAI Codex assisted with experimental design and scripting, result analysis, and manuscript preparation.

\begingroup
\small
\raggedright
\addtolength{\baselineskip}{-0.35pt}
\setlength{\bibsep}{0pt}
\bibliographystyle{plainnat}
\bibliography{references}

@inproceedings{zhou2025dino,
  title = {{DINO-WM}: World Models on Pre-trained Visual Features Enable Zero-shot Planning},
  author = {Zhou, Gaoyue and Pan, Hengkai and LeCun, Yann and Pinto, Lerrel},
  booktitle = {Proceedings of the 42nd International Conference on Machine Learning},
  series = {Proceedings of Machine Learning Research},
  volume = {267},
  pages = {79115--79135},
  year = {2025},
  url = {https://proceedings.mlr.press/v267/zhou25t.html}
}

@article{terver2026jepa,
  title = {What Drives Success in Physical Planning with Joint-Embedding Predictive World Models?},
  author = {Terver, Basile and Yang, Tsung-Yen and Ponce, Jean and Bardes, Adrien and LeCun, Yann},
  journal = {Transactions on Machine Learning Research},
  year = {2026},
  url = {https://openreview.net/forum?id=cHZn5Gdh8e}
}

@inproceedings{yin2026ddp,
  title = {{DDP-WM}: Disentangled Dynamics Prediction for Efficient World Models},
  author = {Yin, Shicheng and Yin, Kaixuan and Chen, Weixing and Liu, Yang and Li, Guanbin and Lin, Liang},
  booktitle = {Proceedings of the 43rd International Conference on Machine Learning},
  series = {Proceedings of Machine Learning Research},
  volume = {306},
  pages = {149240--149258},
  year = {2026},
  url = {https://proceedings.mlr.press/v306/yin26l.html}
}

@inproceedings{maes2026lewm,
  title = {{LeWorldModel}: Stable End-to-End Joint-Embedding Predictive Architecture from Pixels},
  author = {Maes, Lucas and Le Lidec, Quentin and Scieur, Damien and LeCun, Yann and Balestriero, Randall},
  booktitle = {Neural Information Processing Systems (NeurIPS)},
  year = {2026},
  note = {Conference poster},
  url = {https://neurips.cc/virtual/2026/poster/150076}
}

@misc{zhang2026delta,
  title = {{Delta-JEPA}: Learning Action-Sensitive World Models via Latent Difference Decoding},
  author = {Zhang, Zhenghao and Wang, Yuanxiang and Guan, Zhenyu and Yang, Yujia and Shi, Bingkang and Zong, Tianyu and Yi, Hongzhu and Chao, Guoqing and Chen, Xingchen and Yang, Tiankun and Bao, Chenxi and Yu, Tao and Zhou, Jingjing and Xu, Jungang},
  howpublished = {arXiv:2606.31232},
  year = {2026},
  url = {https://arxiv.org/abs/2606.31232}
}

@misc{zhang2026select,
  title = {Do Latent World Models Really Select the Right Actions?},
  author = {Zhang, Zhengshu and Li, Zhiyuan},
  howpublished = {arXiv:2609.05461},
  year = {2026},
  url = {https://arxiv.org/abs/2609.05461v2}
}

@misc{moukheiber2026tempo,
  title = {How Long, Not How Close: A Learned Temporal Metric for Planning in Latent World Models},
  author = {Moukheiber, Lama and Xue, Haotian and Chen, Yongxin},
  howpublished = {arXiv:2610.04988},
  year = {2026},
  url = {https://arxiv.org/abs/2610.04988v2}
}

@misc{mylonas2026costs,
  title = {Learning Latent Goal Costs for Visual World-Model Planning with an Expanding Curriculum},
  author = {Mylonas, Konstantinos and Spyropoulos, Thrasyvoulos},
  howpublished = {arXiv:2611.17529},
  year = {2026},
  url = {https://arxiv.org/abs/2611.17529}
}

@misc{sakib2026anchors,
  title = {Long-Horizon Planning with Latent World Models via Graph Anchors},
  author = {Sakib, Syed Nazmus and Chowdhury, Abdul Monaf and Li, Peizhen and Haque, Nafiul and Chakma, Chandak and Hasan, Md Mehedi and Cao, Zehong and Arman, Shifat E.},
  howpublished = {arXiv:2611.34509},
  year = {2026},
  url = {https://arxiv.org/abs/2611.34509v2}
}

@inproceedings{pinneri2021icem,
  title = {Sample-efficient Cross-Entropy Method for Real-time Planning},
  author = {Pinneri, Cristina and Sawant, Shambhuraj and Blaes, Sebastian and Achterhold, Jan and St{"u}ckler, J{"o}rg and Rol{\'i}nek, Michal and Martius, Georg},
  booktitle = {Proceedings of the 2020 Conference on Robot Learning},
  series = {Proceedings of Machine Learning Research},
  volume = {155},
  pages = {1049--1065},
  year = {2021},
  url = {https://proceedings.mlr.press/v155/pinneri21a.html}
}

@inproceedings{psenka2026grasp,
  title = {Parallel Stochastic Gradient-Based Planning for World Models},
  author = {Psenka, Michael and Rabbat, Michael and Krishnapriyan, Aditi S. and LeCun, Yann and Bar, Amir},
  booktitle = {Proceedings of the 43rd International Conference on Machine Learning},
  series = {Proceedings of Machine Learning Research},
  volume = {306},
  pages = {99906--99930},
  year = {2026},
  url = {https://proceedings.mlr.press/v306/psenka26a.html}
}

@misc{wang2026decision,
  title = {Decision-Metric Alignment in Latent World Models: Diagnostics and Action-Conditioned Objectives for {MPC} Planning},
  author = {Wang, Jiawei and Zuo, Yushen and Rui, Ke and Feng, Yichun and Li, Minglei},
  howpublished = {arXiv:2608.18746},
  year = {2026},
  url = {https://arxiv.org/pdf/2608.18746}
}

@misc{oberweger2026point,
  title = {Does Latent Planning Survive Point Clouds? Action-Conditioned {JEPA} World Models for Geometric Observations and Goals},
  author = {Oberweger, Fabio F. and Schwingshackl, Michael and Murschitz, Markus},
  howpublished = {arXiv:2608.29434},
  year = {2026},
  url = {https://arxiv.org/abs/2608.29434v3}
}

@inproceedings{bar2025navigation,
  title = {Navigation World Models},
  author = {Bar, Amir and Zhou, Gaoyue and Tran, Danny and Darrell, Trevor and LeCun, Yann},
  booktitle = {Proceedings of the IEEE/CVF Conference on Computer Vision and Pattern Recognition},
  pages = {15791--15801},
  year = {2025},
  url = {https://openaccess.thecvf.com/content/CVPR2025/html/Bar_Navigation_World_Models_CVPR_2025_paper.html}
}

@inproceedings{sobal2025pldm,
  title = {Learning from Reward-Free Offline Data: A Case for Planning with Latent Dynamics Models},
  author = {Sobal, Uladzislau and Zhang, Wancong and Cho, Kyunghyun and Balestriero, Randall and Rudner, Tim G. J. and LeCun, Yann},
  booktitle = {Advances in Neural Information Processing Systems},
  volume = {38},
  year = {2025},
  doi = {10.52202/085713-1465}
}

@inproceedings{chun2026sparse,
  title = {Sparse Imagination for Efficient Visual World Model Planning},
  author = {Chun, Junha and Jeong, Youngjoon and Kim, Taesup},
  booktitle = {International Conference on Learning Representations},
  year = {2026},
  url = {https://openreview.net/forum?id=faxcxKINBC}
}

@article{williams2017mppi,
  title = {Model Predictive Path Integral Control: From Theory to Parallel Computation},
  author = {Williams, Grady and Aldrich, Andrew and Theodorou, Evangelos A.},
  journal = {Journal of Guidance, Control, and Dynamics},
  volume = {40},
  number = {2},
  pages = {344--357},
  year = {2017},
  doi = {10.2514/1.G001921},
  url = {https://doi.org/10.2514/1.G001921}
}
\endgroup

\appendix
\section{Evaluation and Reproduction Notes}

The reproduction package contains frozen per-case records, evaluation panels, model and calibration fingerprints, and simulator runners. Running \path{python verify.py} checks the packaged files and rebuilds the six CSV tables. \path{benchmark.csv} supports Table~\ref{tab:main}. Table~\ref{tab:search_comparison} also uses \path{optimizer_transfer.csv}. \path{manuscript_results.csv} records the earlier compact-budget runs and routing control. TwoRoom uses released LeWM weights~\citep{maes2026lewm} and public RGB TwoRoom reimplementations of Delta-JEPA and DINO-WM~\citep{zhang2026delta,zhou2025dino,oberweger2026point}. PointMaze and Wall use the corresponding task checkpoints of DINO-WM, JEPA-WM and DDP-WM~\citep{zhou2025dino,terver2026jepa,yin2026ddp}.

Fixed-bank replay uses 25 primitive actions per candidate in the compact audit, with shared action arrays across backbones. TwoRoom's audit uses terminal feature MSE as its reference score at this common horizon. The closed-loop baseline uses the original scoring configuration for each checkpoint. The Wall example in Figure~\ref{fig:trajectory} is task 0 of the compact-budget DINO-WM panel. The fixed-bank example in Figure~\ref{fig:overview} is task 1 of the standalone Wall audit.

To reproduce the main intervals, group \path{main_episodes.jsonl.gz} by environment and case. Within each environment, draw a bootstrap sample of its starts with replacement, of the same size as its original set. Each selected start contributes three matched model records. Sort environments and starts, use NumPy's default generator with seed 20261203, and take the 2.5th and 97.5th percentiles of 20,000 replicates for success-rate gain and mean steps saved on common successes.

\end{document}